\documentclass{article}

\PassOptionsToPackage{numbers,compress}{natbib}
\usepackage[dblblindworkshop,final]{neurips_2026}
\workshoptitle{VLM4RWD}

\usepackage[utf8]{inputenc}
\usepackage[T1]{fontenc}
\usepackage{url}
\usepackage{booktabs}
\usepackage{graphicx}
\usepackage{amsmath}
\usepackage{amssymb}
\usepackage{nicefrac}
\usepackage{microtype}
\usepackage{xcolor}

\usepackage{multirow}
\usepackage{pifont}
\usepackage{float}
\usepackage{hyperref}
\hypersetup{hidelinks}

\newcommand{\cmark}{\checkmark}
\newcommand{\xmark}{$\times$}

\title{Linguistic and Orientation Anchoring: Diagnosing VLM Failures in Fine-Grained Visual Matching}

\author{%
  Shuyue Feng \\
  The University of Tokyo \\
  Tokyo, Japan \\
  \texttt{shuyuefeng@akg.t.u-tokyo.ac.jp} \\
  \And
  Cedric Caremel \\
  The University of Tokyo \\
  Tokyo, Japan \\
  \texttt{cedric@akg.t.u-tokyo.ac.jp} \\
    \And
  Shintaro Shiba \\
  The University of Tokyo \\
  Tokyo, Japan \\
  \texttt{shiba@akg.t.u-tokyo.ac.jp} \\
    \And
  Yoshihiro Kawahara \\
  The University of Tokyo \\
  Tokyo, Japan \\
  \texttt{@akg.t.u-tokyo.ac.jp} \\
}

\begin{document}

% 中：单 PDF 常见顺序：正文 → 参考文献 → 附录 → Checklist。正文 ≤9 页含图、表；参考文献、终稿致谢、附录、Checklist 不计入。PDF / 补充 ZIP 大小上限以当年官网为准。
% EN: Typical PDF order: body $\to$ references $\to$ appendix $\to$ checklist. Nine content pages incl.\ figures/tables; references, acknowledgments (final), appendix, and checklist are extra. Size caps per official site.
\maketitle

\begin{abstract}
% 中：摘要只能一段。
% EN: The abstract must be a single paragraph.

% 视觉语言模型（VLMs）在许多多模态任务上表现优异，却仍难以完成细粒度视觉比较。已有研究将这一弱点归因于语言锚定（linguistic anchoring）：模型先将视觉 token 转化为可解释的语言表征，再基于这些表征进行推理，从而可能忽略难以描述的视觉细节。本文首先分析前沿闭源 VLMs 在配对匹配任务上的显式推理轨迹。我们选择这些最新且能力最强的模型，是为了检验该问题是否仍存在于当前能力前沿。结果表明，即使不存在可用的语义标签，模型仍倾向于语言化局部结构；随机旋转和缩放会使其准确率显著下降，揭示了方向锚定（orientation anchoring）。然而，闭源模型不开放权重和中间状态，无法用于机制可解释性（mechanistic interpretability）分析。因此，我们转向开源的 Qwen 和 Gemma，开展受控微调并探究其内部机制。仅使用 1000 对合成旋转数据即可大幅缓解方向锚定并泛化到未见的复杂度和形状家族，说明它是一种习得的捷径。视觉表征探测与 Logit Lens 进一步揭示了两种不同的适应路径：微调后的 Qwen 在保持语言表征可解释性的同时保留了原始细粒度视觉信息；Gemma 则在不保留原始视觉对应关系、语言表征可分性也更弱的情况下获得相近性能。

Vision-language models (VLMs) excel across many multimodal tasks but still struggle with fine-grained visual comparison. Prior work attributes this weakness to linguistic anchoring: models map visual tokens to interpretable linguistic representations and reason in the linguistic space, potentially overlooking details that are difficult to verbalize. We first analyze frontier proprietary VLMs on paired matching. We select these latest and most capable models to determine whether the problem persists at the current capability frontier. Even without useful semantic labels, they continue to verbalize local structures, and random rotations and scaling cause substantial accuracy drops, revealing a failure mode we call orientation anchoring. Because proprietary models do not expose their weights or intermediate states, however, they cannot support mechanistic interpretability analysis. We therefore turn to the open-source Qwen and Gemma models for controlled fine-tuning and internal analysis. Fine-tuning on only 1,000 synthetic rotated pairs largely mitigates orientation anchoring and generalizes to unseen complexity levels and shape families, indicating that it is a learned shortcut. Visual-representation probing and logit-lens analysis further reveal two distinct adaptations: fine-tuned Qwen preserves fine-grained information from the original visual representation while remaining linguistically interpretable, whereas Gemma achieves comparable performance without preserving the original visual correspondence and with weaker linguistic separability.

\end{abstract}

\section{Introduction}

Vision-language models (VLMs) perform strongly on visual question answering, image captioning, and document understanding, yet their accuracy can approach chance on tasks that demand fine-grained visual perception, such as determining whether two images depict the same object or matching keypoints across viewpoints \citep{tong2024eyes,fu2024blink}. This weakness cannot be attributed solely to the visual encoder: direct readouts of a VLM's own encoder representations can approach the task ceiling even when querying the complete model through language yields near-chance performance \citep{fu2025hidden}. The information is encoded, but not used. This gap is amplified in downstream applications. When fine-grained visual evidence fails to guide prediction, models may fall back on linguistic priors and hallucinate objects that are absent from the image \citep{rohrbach2018object,li2023object}. Vision-language-action (VLA) models carry related vulnerabilities into physical control: controlled changes to object layout, camera viewpoint, and the robot's initial state sharply reduce success rates, while variations in instruction wording have substantially smaller effects \citep{fei2025liberoplus}. Recent mechanistic work suggests the form of the underlying shortcut. Visual-token representations become progressively more interpretable in the vocabulary space inside the language model \citep{neo2025towards}. The semantic-anchoring hypothesis connects this transformation to behavior: when a visual entity maps to a familiar concept, a VLM can bypass direct visual comparison and instead reason over the retrieved label; fine-tuning on synthetic paired data can improve this behavior \citep{shahgir2026vlms}.

We begin with the behavior of frontier proprietary VLMs because they provide the strongest test of whether the problem remains relevant. Their explicit reasoning traces show that, even when no useful semantic label exists, they do not switch to direct visual comparison. Instead, they verbalize local structures---for example, ``a closed loop protruding from the upper left''---and compare these descriptions. Linguistic anchoring has moved from object-level labels to sub-object descriptions. Because these descriptions are tied to absolute orientation, we predict that rotation should invalidate them. A paired-matching evaluation confirms this prediction: accuracy falls from 60.7\% to 44.0\% for Opus~5, from 87.3\% to 44.0\% for GPT-5.6-sol, and from 78.7\% to 36.7\% for Qwen3.8-Max. We call this dependence \emph{orientation anchoring}. Its presence in the latest and most capable proprietary models shows that it is not confined to earlier or weaker systems.

Proprietary models can establish the importance of the problem, but they cannot reveal its internal cause: their weights, hidden states, and layer-wise residual streams are inaccessible, and they cannot be fine-tuned under controlled data conditions. We therefore turn to the open-source Qwen3-VL-2B and Gemma~3-4B models for mechanistic interpretability. Fine-tuning on only 1,000 rotated pairs substantially mitigates orientation anchoring: on transformed tests, Qwen reaches 90.6\% and Gemma reaches 86.0\%, compared with approximately 58\% after untransformed fine-tuning. This demonstrates that orientation anchoring is a learned shortcut rather than an inherent architectural limitation.

Using these internally accessible models, we examine whether the residual stream preserves the original visual features and whether logit-lens projections remain linguistic \citep{alain2017probes,nostalgebraist2020logitlens,belrose2023tunedlens}. Qwen uses both original visual and linguistic information, showing that linguistic transformation does not necessarily erase fine-grained detail; Gemma is weak on both measures despite achieving comparable accuracy. Together, the results point to a shared source of linguistic and orientation anchoring: when training data presents objects in canonical poses and makes them reliably nameable, neither fine-grained visual comparison nor rotation invariance is required, allowing shortcut solutions to dominate \citep{geirhos2020shortcut}. This paper makes the following contributions:

\begingroup
\setlength{\topsep}{3pt}
\setlength{\partopsep}{0pt}
\setlength{\itemsep}{1pt}
\setlength{\parsep}{0pt}
\setlength{\parskip}{0pt}
\begin{itemize}
  \item Frontier VLMs verbalize sub-object structure instead of directly comparing fine-grained visual features.
  \item We identify \emph{orientation anchoring} and show that transformed fine-tuning can mitigate this learned shortcut.
  \item Probes reveal distinct adaptations: Qwen uses both original visual and linguistic features, whereas Gemma uses neither.
\end{itemize}
\endgroup

\section{From Linguistic Anchoring to Orientation Anchoring}

%我们以 high 推理强度测试 Opus~5 在未变换未知形状上的显式推理（完整示例见附录~\ref{app:A}）。模型虽回答正确，却依赖“左上闭环”“右下线尾”等局部语言描述，表明语言锚定已从对象标签下沉到亚对象结构。这些描述依赖绝对方向，由此产生可检验预测：旋转保持对象身份，却会破坏描述并降低匹配性能。下文在闭源模型及 Qwen3-VL、Gemma~3 家族上检验该预测。

We inspect Opus~5's explicit reasoning on untransformed unknown shapes with high reasoning effort (Appendix~\ref{app:A}). Despite answering correctly, it relies on local descriptions such as ``a closed loop protruding from the upper left'' and ``a short tail extending toward the lower right.'' Linguistic anchoring has shifted from object labels to sub-object structure. Because these descriptions use absolute orientation, rotation should preserve identity while disrupting the model's matching strategy. We test this prediction on proprietary models and the open-source Qwen3-VL and Gemma~3 families.

\subsection{Experimental Setup}
%我们将语义锚定任务~\citep{shahgir2026vlms}按形状是否可命名（已知/未知）及是否变换交叉为四种条件。未知形状包含 squiggle 与 Voronoi 两个家族、各五档复杂度（图~\ref{fig:shape_examples}）。变换条件对参考图和候选图独立施加 $0^\circ$--$360^\circ$ 旋转与 $0.7$--$1.5$ 缩放。闭源模型以 medium 推理强度在每档 30 对未知形状上评测（共 150 对）；开源测试包含 1,000 对已知形状及每个家族、每档 200 对未知形状（共 2,000 对）。变换前后按底层样本配对。我们分别报告闭源模型总体准确率的 Wilson 95\% 区间、开源模型配对差值的 Newcombe 95\% 区间，并以单侧精确二项检验比较 25\% 随机水平。区间仅反映测试集抽样不确定性。

\begin{figure}[!t]
  \centering
  \includegraphics[width=\linewidth]{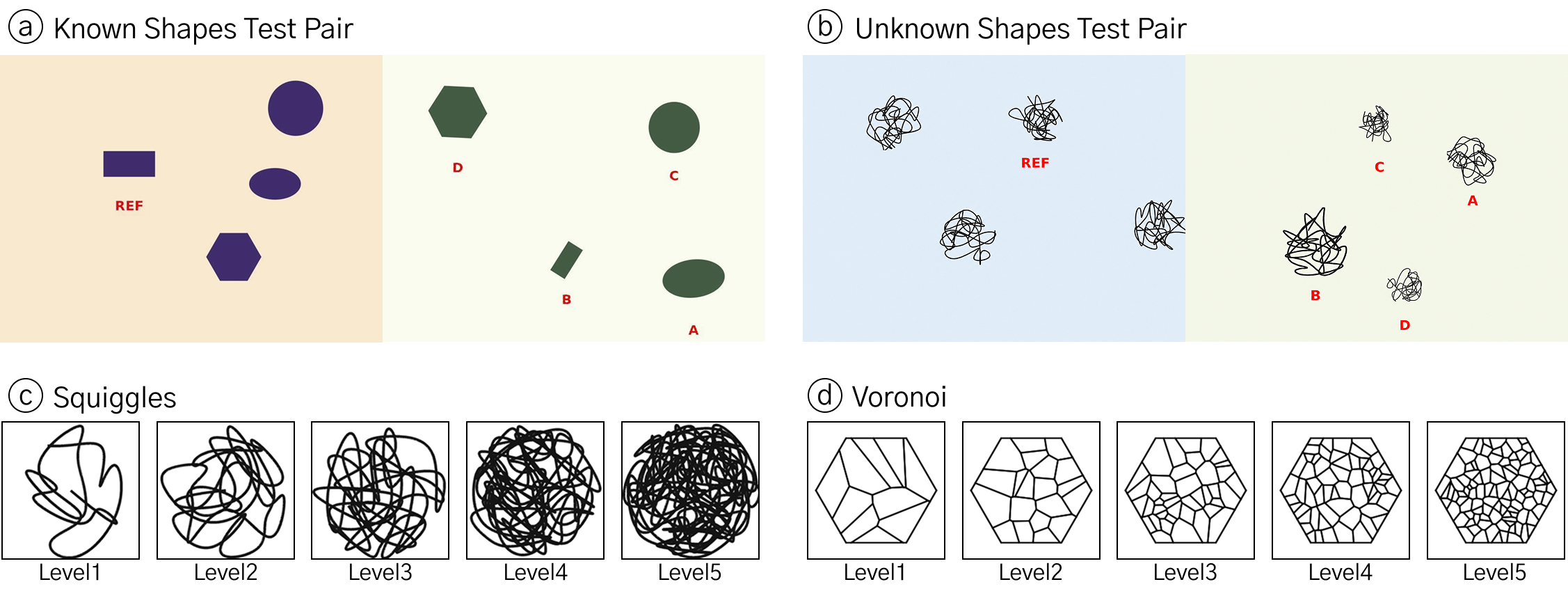}
  \caption{Paired matching under rotation and scale. Known shapes retain stable labels; unknown squiggle and Voronoi shapes require visual correspondence across five complexity levels.}
  \label{fig:shape_examples}
\end{figure}

We cross the semantic-anchoring task's \citep{shahgir2026vlms} known/unknown shapes with untransformed/transformed targets. Unknown shapes comprise squiggle and Voronoi families at five complexities (Figure~\ref{fig:shape_examples}). Transformations independently rotate reference and candidate images by $0^\circ$--$360^\circ$ and scale them by $0.7$--$1.5$. Proprietary models use medium reasoning effort on 30 unknown-shape pairs per level (150 total). Open-source tests contain 1,000 known pairs and 200 unknown pairs per family and level (2,000 total), paired across transformation conditions. We report Wilson 95\% intervals for proprietary-model accuracy, Newcombe 95\% intervals for open-source paired differences, and one-sided exact binomial tests against 25\% chance. Intervals capture test-set sampling uncertainty only.

\subsection{Results of Closed-Source Large Models}
%表~\ref{tab:closed_source_unseen_shape}显示，三种闭源模型在未变换条件下均高于 25\% 随机水平，但旋转和缩放使 Opus~5、GPT-5.6-sol、Qwen3.8-Max 分别下降 16.7、43.3、42.0 个百分点。后两者原本最强，却失去大部分高于随机的优势，说明固定方向性能不等于跨位姿对应。结合显式推理轨迹，这支持模型依赖绝对方向语言描述的预测；我们称之为\emph{方向锚定}。

All three proprietary models exceed 25\% chance without transformations (Table~\ref{tab:closed_source_unseen_shape}), but rotation and scaling reduce Opus~5, GPT-5.6-sol, and Qwen3.8-Max by 16.7, 43.3, and 42.0 points. The latter two lose most of their above-chance advantage despite being strongest initially, so fixed-orientation performance does not imply pose-stable correspondence. Combined with the reasoning traces, these drops support our predicted reliance on absolute-orientation descriptions, which we call \emph{orientation anchoring}.

\begin{table}[!t]
  \centering
  \caption{Proprietary-model accuracy (\%) on unknown shapes by complexity. Brackets are Wilson 95\% intervals for overall accuracy ($n=150$); chance is 25\%.}
  \label{tab:closed_source_unseen_shape}
  \begin{tabular}{lccccccc}
    \toprule
    Model & Transform & Level 1 & Level 2 & Level 3 & Level 4 & Level 5 & Overall \\
    \midrule
    \multirow{2}{*}{Opus 5}
      & \xmark & 93 & 70 & 60 & 33 & 47 & 60.7 {\scriptsize [52.7, 68.1]} \\
      & \cmark & 73 & 40 & 43 & 33 & 30 & 44.0 {\scriptsize [36.3, 52.0]} \\
    \midrule
    \multirow{2}{*}{GPT-5.6-sol}
      & \xmark & 100 & 100 & 97 & 83 & 57 & 87.3 {\scriptsize [81.1, 91.7]} \\
      & \cmark & 70  & 67  & 23 & 30 & 30 & 44.0 {\scriptsize [36.3, 52.0]} \\
    \midrule
    \multirow{2}{*}{Qwen3.8-Max}
      & \xmark & 93 & 83 & 77 & 73 & 67 & 78.7 {\scriptsize [71.4, 84.5]} \\
      & \cmark & 47 & 50 & 33 & 27 & 27 & 36.7 {\scriptsize [29.4, 44.6]} \\
    \bottomrule
  \end{tabular}
\end{table}

\subsection{Results of Open-Source VLMs}
%表~\ref{tab:open_source_known_unknown}与图~\ref{fig:open_source_complexity}显示，已知形状因标签对旋转和缩放不敏感，仅小幅下降~\citep{shahgir2026vlms}。未知形状上，Qwen3-VL-4B、Qwen3-VL-8B、Gemma~3-12B 分别下降 7.0、14.4、4.5 个百分点，配对 95\% 区间均不含零，相当于移除其 61\%、72\%、55\% 的高于随机优势；已知形状仅损失 3--10\%。较小模型的差值区间含零源于地板效应：Gemma~3-4B 两种条件均处于随机水平，Qwen3-VL-2B 变换后也降至随机。因此，规模提升固定方向匹配，却不自动产生跨方向对应。

\begin{table}[!t]
  \centering
  \caption{Open-source VLM accuracy (\%). $\Delta$ is the transformation-induced loss with Newcombe 95\% CI; $^{\dagger}$ denotes no significant improvement over 25\% chance ($p>0.05$).}
  \label{tab:open_source_known_unknown}
  \begin{tabular}{lcccccccc}
    \toprule
    & & \multicolumn{2}{c}{Accuracy} & \multicolumn{2}{c}{$\Delta$ Known} & \multicolumn{2}{c}{$\Delta$ Unknown} \\
    \cmidrule(lr){3-4} \cmidrule(lr){5-6} \cmidrule(lr){7-8}
    Model & Transform & Known & Unknown & $\Delta$ & 95\% CI & $\Delta$ & 95\% CI \\
    \midrule
    \multirow{2}{*}{Qwen3-VL-2B}
      & \xmark & 58.8 & 28.1 & \multirow{2}{*}{6.5} & \multirow{2}{*}{[2.9, 10.1]} & \multirow{2}{*}{1.8} & \multirow{2}{*}{[$-$0.8, 4.4]} \\
      & \cmark & 52.3 & 26.3$^{\dagger}$ & & & & \\
    \midrule
    \multirow{2}{*}{Qwen3-VL-4B}
      & \xmark & 93.7 & 36.5 & \multirow{2}{*}{6.7} & \multirow{2}{*}{[4.2, 9.2]} & \multirow{2}{*}{7.0} & \multirow{2}{*}{[4.3, 9.6]} \\
      & \cmark & 87.0 & 29.4 & & & & \\
    \midrule
    \multirow{2}{*}{Qwen3-VL-8B}
      & \xmark & 97.7 & 45.0 & \multirow{2}{*}{2.2} & \multirow{2}{*}{[0.7, 3.8]} & \multirow{2}{*}{14.4} & \multirow{2}{*}{[11.4, 17.2]} \\
      & \cmark & 95.5 & 30.6 & & & & \\
    \midrule
    \multirow{2}{*}{Gemma~3-4B}
      & \xmark & 50.0 & 25.4$^{\dagger}$ & \multirow{2}{*}{3.9} & \multirow{2}{*}{[0.2, 7.6]} & \multirow{2}{*}{0.9} & \multirow{2}{*}{[$-$1.7, 3.4]} \\
      & \cmark & 46.1 & 24.6$^{\dagger}$ & & & & \\
    \midrule
    \multirow{2}{*}{Gemma~3-12B}
      & \xmark & 65.1 & 33.2 & \multirow{2}{*}{2.7} & \multirow{2}{*}{[$-$1.0, 6.4]} & \multirow{2}{*}{4.5} & \multirow{2}{*}{[2.3, 6.7]} \\
      & \cmark & 62.4 & 28.8 & & & & \\
    \bottomrule
  \end{tabular}
\end{table}

\begin{figure}[!t]
  \centering
  \includegraphics[width=0.7\linewidth]{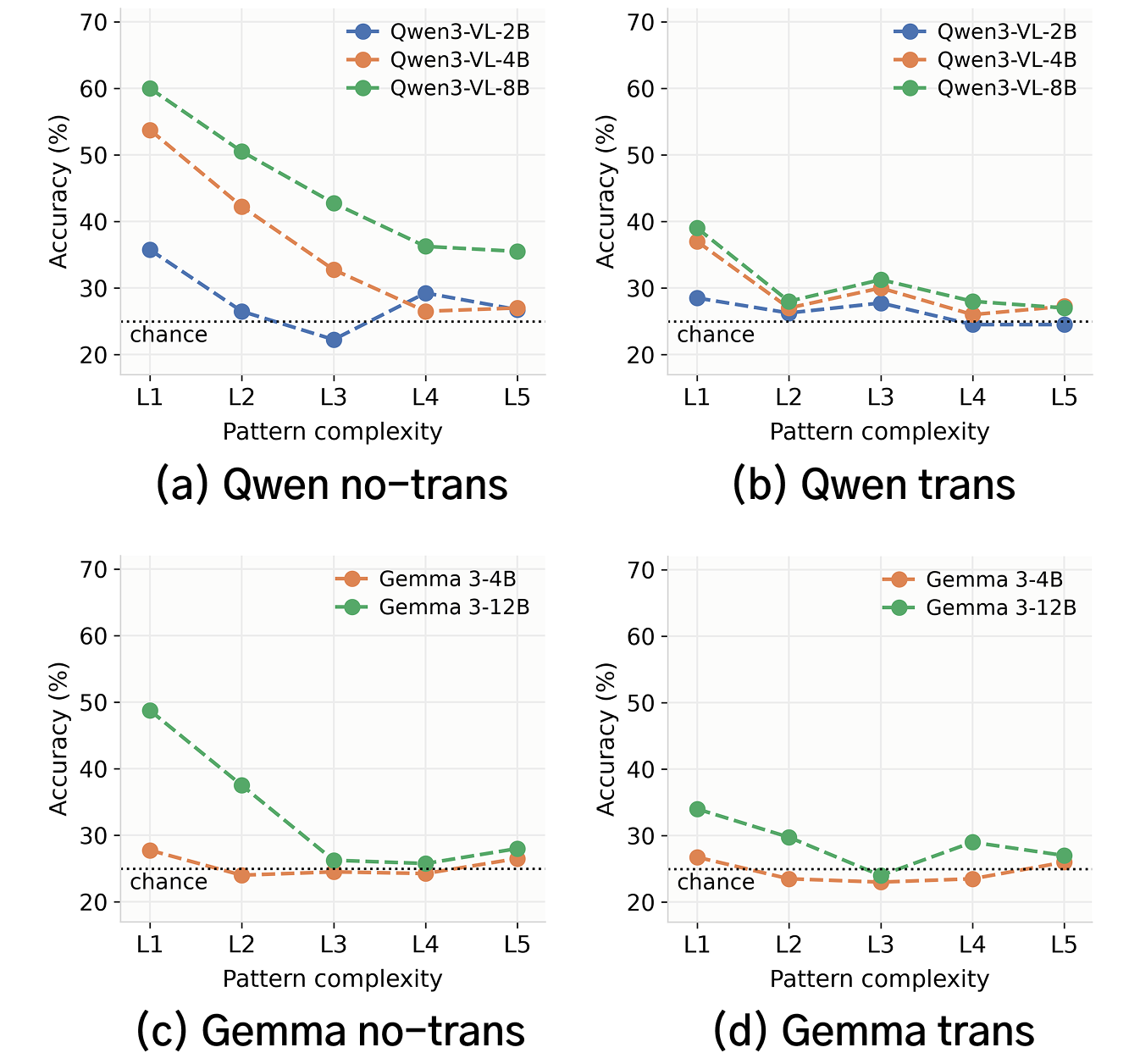}
  \caption{Unknown-shape accuracy by complexity. Transformations erase much of the larger models' advantage, while smaller models remain near the 25\% floor.}
  \label{fig:open_source_complexity}
\end{figure}

Known shapes degrade modestly because labels such as ``hexagon'' survive rotation and scaling \citep{shahgir2026vlms}. Unknown shapes do not: Qwen3-VL-4B, Qwen3-VL-8B, and Gemma~3-12B lose 7.0, 14.4, and 4.5 points, with paired 95\% intervals excluding zero (Table~\ref{tab:open_source_known_unknown}). These drops remove 61\%, 72\%, and 55\% of their margins above chance, versus only 3--10\% for known shapes. The smaller-model intervals include zero because of a floor effect: Gemma~3-4B is at chance in both unknown conditions, and Qwen3-VL-2B reaches chance after transformation. Thus, scale improves fixed-orientation matching without ensuring cross-orientation correspondence (Figure~\ref{fig:open_source_complexity}).

\section{Learning to Overcome Orientation Anchoring}
%未变换未知形状上的微调可改善匹配~\citep{shahgir2026vlms}，却可能保留绝对方向依赖。我们固定任务、模型和数据量，仅改变训练对是否包含旋转与缩放，以检验方向锚定能否被学习消除；随后用视觉探测与 Logit Lens 分析原始视觉对应和词表可分性的变化。

Fine-tuning on untransformed unknown shapes improves matching \citep{shahgir2026vlms} but may retain absolute-orientation dependence. Holding task, model, and data budget fixed, we vary only whether training pairs contain rotation and scaling, then probe preservation of original visual correspondence and vocabulary-space separability.

\subsection{Experimental Setup}
%我们用 1,000 对 Level~3 squiggle 微调 Qwen3-VL-2B 和 Gemma~3-4B。FT-notrans 使用原图，FT-trans 独立旋转并缩放图像，其余设置一致。测试覆盖 squiggle 与未见 Voronoi 家族的 Levels~1--5，且训练、测试随机种子不重叠。
%
%视觉对应探测~\citep{alain2017probes}以正确候选的 layer~0 特征为查询，用 MaxSim 在各层候选区域中匹配；探测准确率越高，初始视觉对应越可恢复。Logit Lens~\citep{nostalgebraist2020logitlens,belrose2023tunedlens}则将视觉 token 投影到词表，并计算两实体 token 集合的 Jaccard 距离：
%\begin{equation}
%D_J(A,B\mid L)=1-\frac{|\mathrm{LL}_L(\mathcal{V}_A)\cap\mathrm{LL}_L(\mathcal{V}_B)|}{|\mathrm{LL}_L(\mathcal{V}_A)\cup\mathrm{LL}_L(\mathcal{V}_B)|}.
%\end{equation}
%其中，$\mathrm{LL}_L(\mathcal{V}_X)$ 为实体 $X$ 在第 $L$ 层的 top-1 投影 token 集合。距离越高表示词表可分性越强，但不证明模型因果依赖语言表征。

We fine-tune Qwen3-VL-2B and Gemma~3-4B on 1,000 Level~3 squiggle pairs. FT-notrans uses original images; FT-trans independently rotates and scales them, with all else fixed. Tests cover Levels~1--5 of both squiggles and the unseen Voronoi family using seeds disjoint from training.

The visual-correspondence probe \citep{alain2017probes} uses the ground-truth candidate's layer-0 feature as a query and MaxSim to match candidate regions at each layer; accuracy measures whether the initial correspondence remains recoverable. The logit lens \citep{nostalgebraist2020logitlens,belrose2023tunedlens} projects visual tokens into the vocabulary and compares entity token sets by
\begin{equation}
D_J(A,B\mid L)=1-\frac{|\mathrm{LL}_L(\mathcal{V}_A)\cap\mathrm{LL}_L(\mathcal{V}_B)|}{|\mathrm{LL}_L(\mathcal{V}_A)\cup\mathrm{LL}_L(\mathcal{V}_B)|}.
\end{equation}
where $\mathrm{LL}_L(\mathcal{V}_X)$ is entity $X$'s top-1 token set at layer $L$. Larger distance means greater vocabulary-space separability, not causal reliance on linguistic representations.

\subsection{Results of Fine-Tuned Models}
%两种微调在未变换测试上均远超基线，且 FT-trans 在 squiggle 上不弱于 FT-notrans，说明变换监督未牺牲普通匹配（表~\ref{tab:notrans}）。在变换 squiggle 上，FT-trans 将 Qwen 从 58.6\% 提升至 90.6\%，将 Gemma 从 58.0\% 提升至 86.0\%，并覆盖 Levels~1--5；在未见 Voronoi 上也有总体提升但仍受跨家族偏移影响（表~\ref{tab:trans}）。两种训练仅位姿分布不同，因此方向锚定是可学习捷径，而非架构限制。

Both variants outperform the baselines on untransformed tests, and FT-trans matches or exceeds FT-notrans on squiggles, preserving ordinary matching (Table~\ref{tab:notrans}). On transformed squiggles, FT-trans raises Qwen from 58.6\% to 90.6\% and Gemma from 58.0\% to 86.0\%, with gains across Levels~1--5; it also improves unseen Voronoi overall, although cross-family performance remains lower (Table~\ref{tab:trans}). Because the training sets differ only in pose variation, orientation anchoring is a learned shortcut rather than an architectural constraint.

\begin{table}[!t]
\centering
\caption{Untransformed-test accuracy (\%). Each level has $n=200$; brackets below Avg are pooled Wilson 95\% intervals ($n=1000$).}
\label{tab:notrans}
\small
\renewcommand{\arraystretch}{1.25}
\setlength{\tabcolsep}{5.5pt}
\begin{tabular}{l c ccc ccc}
\hline
Model & Level & \multicolumn{3}{c}{Squiggles} & \multicolumn{3}{c}{Voronoi} \\
\cline{3-5} \cline{6-8}
      & & Base & FT-notrans & FT-trans & Base & FT-notrans & FT-trans \\
\hline
            & 1   & 39.5 & 99.0 & 100.0 & 32.0 & 90.5 & 91.5 \\
            & 2   & 27.5 & 98.5 & 99.5  & 25.5 & 79.0 & 75.5 \\
Qwen3-VL-2B & 3   & 19.5 & 99.0 & 100.0 & 25.0 & 61.0 & 58.5 \\
            & 4   & 31.0 & 98.5 & 99.5  & 27.5 & 58.5 & 53.5 \\
            & 5   & 28.5 & 98.5 & 97.5  & 25.0 & 50.5 & 49.0 \\
            & Avg & 29.2 & 98.7 & 99.3  & 27.0 & 67.9 & 65.6 \\
            &     & {\scriptsize [26.5, 32.1]} & {\scriptsize [97.8, 99.2]} & {\scriptsize [98.6, 99.7]} &
                    {\scriptsize [24.3, 29.8]} & {\scriptsize [64.9, 70.7]} & {\scriptsize [62.6, 68.5]} \\
\hline
           & 1   & 32.5 & 100.0 & 99.5  & 23.0 & 85.0 & 84.5 \\
           & 2   & 27.5 & 99.5  & 100.0 & 20.5 & 80.5 & 76.5 \\
Gemma~3-4B & 3   & 23.5 & 99.0  & 99.5  & 25.5 & 63.5 & 57.0 \\
           & 4   & 25.5 & 95.0  & 98.0  & 23.0 & 56.5 & 53.0 \\
           & 5   & 28.0 & 78.5  & 90.5  & 25.0 & 51.5 & 45.0 \\
           & Avg & 27.4 & 94.4  & 97.5  & 23.4 & 67.4 & 63.2 \\
           &     & {\scriptsize [24.7, 30.2]} & {\scriptsize [92.8, 95.7]} & {\scriptsize [96.3, 98.3]} &
                   {\scriptsize [20.9, 26.1]} & {\scriptsize [64.4, 70.2]} & {\scriptsize [60.2, 66.1]} \\
\hline
\end{tabular}
\end{table}

\begin{table}[!t]
\centering
\caption{Transformed-test accuracy (\%). Each level has $n=200$; brackets below Avg are pooled Wilson 95\% intervals ($n=1000$).}
\label{tab:trans}
\small
\renewcommand{\arraystretch}{1.25}
\setlength{\tabcolsep}{5.5pt}
\begin{tabular}{l c ccc ccc}
\hline
Model & Level & \multicolumn{3}{c}{Squiggles} & \multicolumn{3}{c}{Voronoi} \\
\cline{3-5} \cline{6-8}
      & & Base & FT-notrans & FT-trans & Base & FT-notrans & FT-trans \\
\hline
            & 1   & 34.0 & 76.5 & 97.5 & 23.0 & 53.0 & 69.5 \\
            & 2   & 25.5 & 71.0 & 96.5 & 27.0 & 44.5 & 63.5 \\
Qwen3-VL-2B & 3   & 30.0 & 53.0 & 92.5 & 25.0 & 40.0 & 50.5 \\
            & 4   & 22.5 & 47.0 & 88.5 & 26.5 & 36.0 & 40.5 \\
            & 5   & 25.5 & 45.5 & 78.0 & 23.5 & 26.0 & 42.5 \\
            & Avg & 27.5 & 58.6 & 90.6 & 25.1 & 39.9 & 53.3 \\
            &     & {\scriptsize [24.8, 30.3]} & {\scriptsize [55.5, 61.6]} & {\scriptsize [88.6, 92.3]} &
                    {\scriptsize [22.5, 27.9]} & {\scriptsize [36.9, 43.0]} & {\scriptsize [50.2, 56.4]} \\
\hline
           & 1   & 28.5 & 68.5 & 91.5 & 25.0 & 45.5 & 55.5 \\
           & 2   & 22.5 & 71.0 & 94.0 & 24.5 & 40.5 & 44.5 \\
Gemma~3-4B & 3   & 23.5 & 51.0 & 88.0 & 22.5 & 36.0 & 37.0 \\
           & 4   & 23.5 & 56.0 & 82.0 & 23.5 & 27.5 & 35.5 \\
           & 5   & 27.0 & 43.5 & 74.5 & 25.0 & 38.5 & 37.0 \\
           & Avg & 25.0 & 58.0 & 86.0 & 24.1 & 37.6 & 41.9 \\
           &     & {\scriptsize [22.4, 27.8]} & {\scriptsize [54.9, 61.0]} & {\scriptsize [83.7, 88.0]} &
                   {\scriptsize [21.6, 26.8]} & {\scriptsize [34.7, 40.6]} & {\scriptsize [38.9, 45.0]} \\
\hline
\end{tabular}
\end{table}

\subsection{Mechanistic Analysis: Visual Retention and Vocabulary Alignment}

%图~\ref{fig:visual_feature_probe}展示初始视觉对应关系能否在残差流中被逐层恢复。Qwen 基线的探测准确率随层数下降，在变换测试上尤其接近随机水平；两种微调模型则明显更高。FT-trans 在变换测试中全程优于 FT-notrans，并在中后层达到最高值，说明变换监督促使模型在处理旋转目标时持续保留与初始细粒度视觉特征的对应。Gemma 呈现完全不同的模式：无论基线还是微调版本，探测准确率在第一个 Transformer 层后都迅速降至接近随机水平，且模型之间没有持续分离。然而，FT-trans Gemma 在行为评测中仍达到很高准确率。因此，该结果不能解释为 Gemma“没有视觉信息”，而应解释为解决任务所需的信息不再保持与 layer~0 相同、可由本探测器恢复的几何结构。

\begin{figure}[!t]
  \centering
  \includegraphics[width=\linewidth]{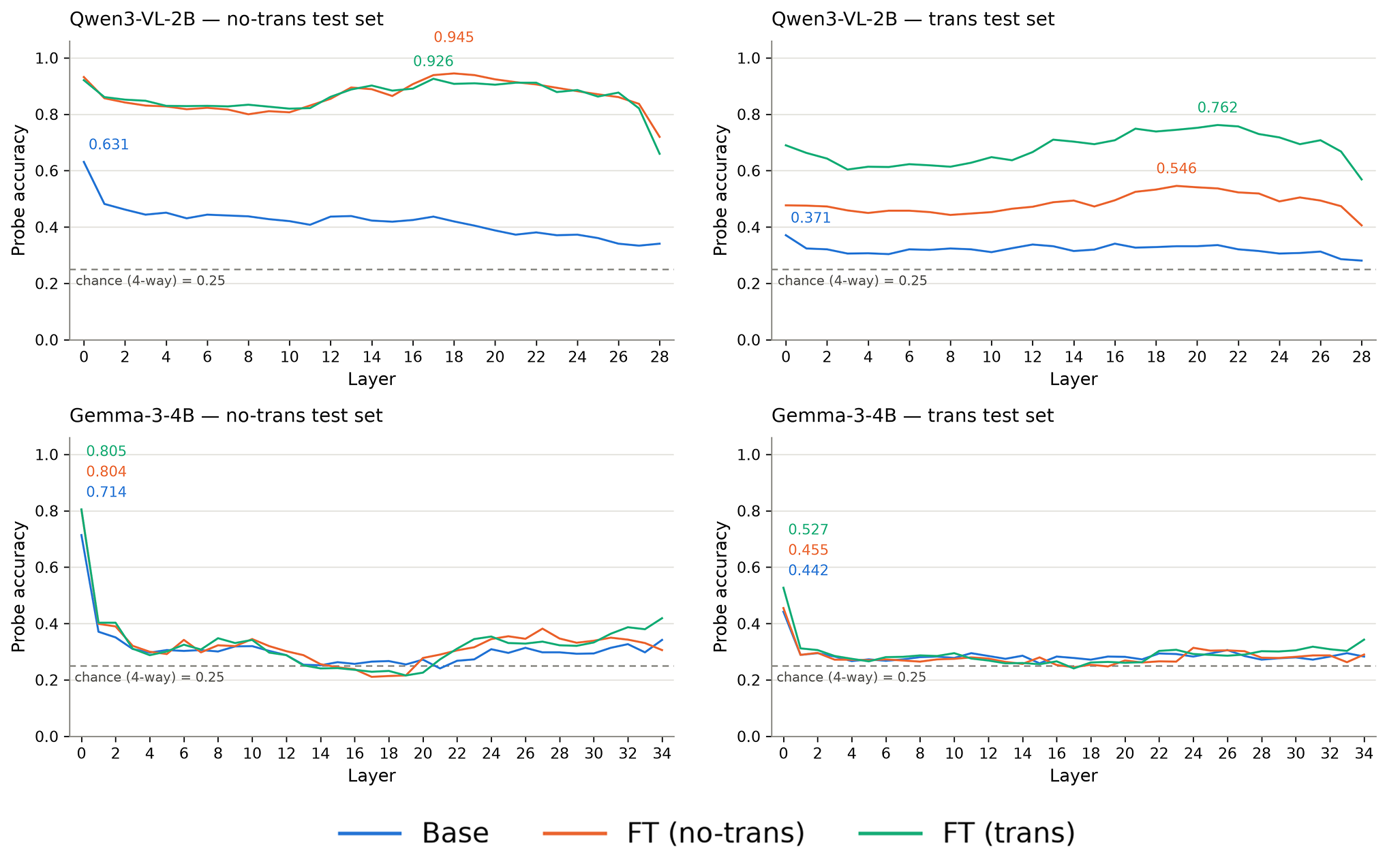}
  \caption{Layer-wise visual-correspondence probe accuracy on untransformed (left) and transformed (right) test sets. Fine-tuned Qwen preserves the original layer-0 visual features throughout the residual stream, with FT-trans strongest under transformation. Gemma falls near chance after the first Transformer layer for all variants despite its high matching accuracy, indicating that it does not use the original visual features in the same form.}
  \label{fig:visual_feature_probe}
\end{figure}

Figure~\ref{fig:visual_feature_probe} tracks whether correspondence in the initial visual features remains recoverable from the residual stream. For Qwen, baseline probe accuracy declines across layers and is particularly close to chance on transformed inputs, whereas both fine-tuned variants remain substantially higher. FT-trans consistently exceeds FT-notrans on the transformed test and peaks in the middle-to-late layers, indicating that transformation supervision encourages the model to preserve fine-grained correspondence with its initial visual features while processing rotated targets. Gemma exhibits a qualitatively different pattern: for the baseline and both fine-tuned variants, probe accuracy falls close to chance immediately after the first Transformer layer, with no sustained separation among the models. Yet FT-trans Gemma still attains high behavioral accuracy. This does not imply that Gemma contains no visual information; rather, the task-relevant information is no longer organized in the layer-0 geometry recoverable by this probe.

%图~\ref{fig:jaccard_distance}进一步比较词表空间中的逐层可分性。Qwen 的三种版本在大多数层都保持较高且相近的 Jaccard 距离；微调并未削弱其视觉 token 在词表投影下的可分性。附录~\ref{app:C}中的 top-1 token 进一步显示，微调后的 Qwen 仍会为局部形状特征产生可解释的语言标签。结合视觉探测结果，Qwen 说明细粒度视觉对应关系与语言化表征可以在同一残差流中共存，视觉信息被投影到词表并不必然意味着其被覆盖。Gemma 的微调版本则在中后层表现出比自身基线更低的 Jaccard 距离，同时也没有保留可由 layer~0 探测器恢复的视觉几何结构。两个结果共同表明 Gemma 并未简单沿用 Qwen 的同一种策略，并与其形成任务特定第三类表征的假设一致。不过，这仍是由两个观测指标支持的解释，而非对该表征性质的完整识别。

\begin{figure}[!t]
  \centering
  \includegraphics[width=\linewidth]{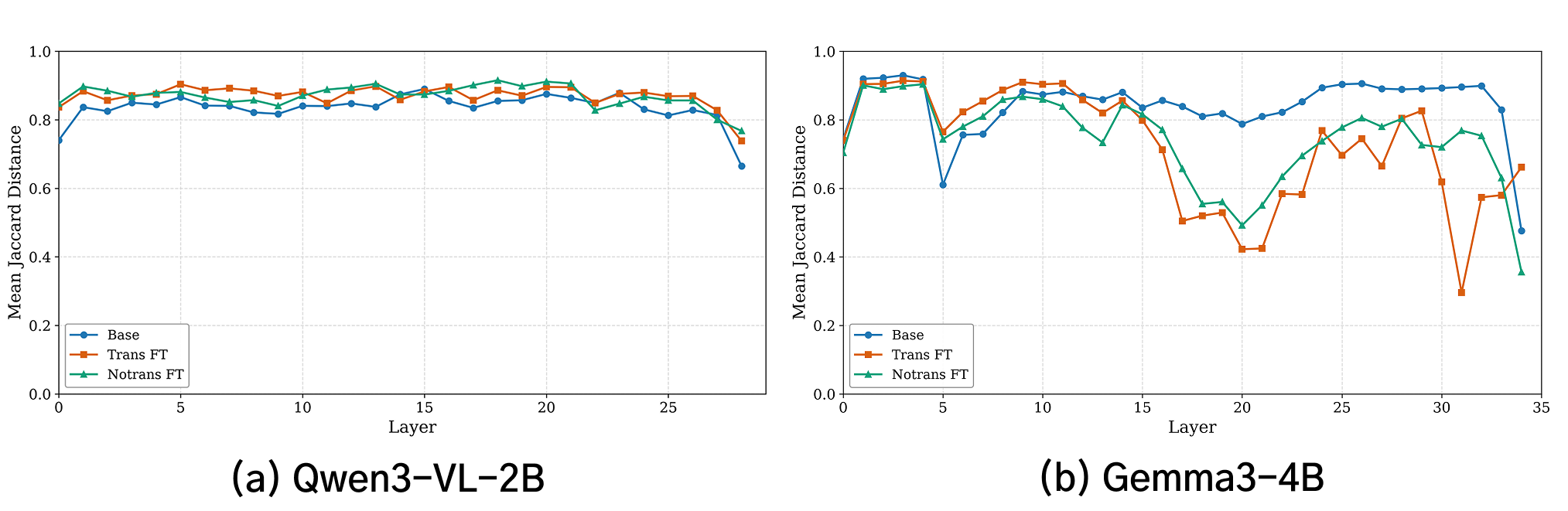}
  \caption{Mean layer-wise Jaccard distance between the logit-lens token sets of compared entities; higher values indicate greater separation in vocabulary space. Fine-tuned Qwen remains highly separable, showing that it continues to use linguistic features while preserving the original visual features in Figure~\ref{fig:visual_feature_probe}. Fine-tuned Gemma becomes less separable and also fails the visual-correspondence probe, indicating that it uses neither the original visual nor linguistic features.}
  \label{fig:jaccard_distance}
\end{figure}

Figure~\ref{fig:jaccard_distance} complements this result with layer-wise separability under the vocabulary projection. All three Qwen variants maintain similarly high Jaccard distances across most layers, so fine-tuning does not reduce the vocabulary-space separability of their visual tokens. The top-1 tokens in Appendix~\ref{app:C} further show that fine-tuned Qwen continues to produce interpretable labels for local shape features. Combined with the visual probe, this demonstrates that fine-grained visual correspondence and linguistic representations can coexist in the same residual stream: projection into vocabulary space does not necessarily overwrite visual detail. The fine-tuned Gemma variants, by contrast, show lower Jaccard distances than their own baseline through much of the middle and later network, while also failing to preserve the layer-0 geometry recovered by the visual probe. Together, these observations show that Gemma does not simply adopt the same strategy as Qwen and are consistent with a task-specific third representation. We treat this as a mechanistically supported hypothesis, however, rather than a complete characterization of that representation.

\section{Related Work}
%已有研究表明，VLM 在细粒度感知、几何与关系推理上仍显著落后，并容易依赖语言先验~\citep{fu2024blink,rahmanzadehgervi2024blind,tong2024eyes,kamath2023up}。组合匹配还常退化为词袋线索~\citep{thrush2022winoground,yuksekgonul2023bags}。这种视觉缺口也表现为物体幻觉~\citep{li2023object,guan2024hallusionbench,liu2024mitigating}和位姿脆弱性：方向判断可能接近随机，视角、场景布局或初始状态的小幅变化也会显著降低 VLA 性能~\citep{tasnim2025orienting,fei2025liberoplus}；相关评测包含 OpenVLA 和 $\pi_0$ 等系统~\citep{kim2025openvla,black2024pi0}。然而，即使最终回答错误，探测研究仍可从模型内部恢复任务相关或空间视觉信号~\citep{fu2025hidden,liu2025visual,elbanani2024probing}，说明瓶颈不仅是视觉信息的编码，更是其能否被后续推理利用。

Prior work shows that VLMs remain weak on fine-grained perception, geometry, and relational reasoning, often relying on linguistic priors instead \citep{fu2024blink,rahmanzadehgervi2024blind,tong2024eyes,kamath2023up}. Compositional matching can likewise collapse to bag-of-words cues \citep{thrush2022winoground,yuksekgonul2023bags}. The same visual gap appears in object hallucination \citep{li2023object,guan2024hallusionbench,liu2024mitigating} and pose sensitivity: orientation judgments can approach chance, while modest changes in viewpoint, scene layout, or initial state substantially degrade VLA performance \citep{tasnim2025orienting,fei2025liberoplus}. These evaluations include systems such as OpenVLA and $\pi_0$ \citep{kim2025openvla,black2024pi0}. Yet probing studies can recover task-relevant or spatial visual signals even when the final answer is wrong \citep{fu2025hidden,liu2025visual,elbanani2024probing}, suggesting that the bottleneck lies not only in encoding visual detail but also in making it available to reasoning.

%机制研究发现，视觉 token 在语言模型内部逐渐与词表可解释方向对齐，并追踪了视觉信息在不同层中的流动和退化~\citep{belrose2023tunedlens,neo2025towards,liu2025visual,kaduri2025whats}；因果追踪则用于定位多模态信息通路~\citep{palit2023causal}。语义锚定进一步提出，模型可能使用熟悉标签上的推理替代直接视觉比较~\citep{shahgir2026vlms}。本文将这一解释扩展到亚对象级语言描述，并通过仅改变训练位姿分布的对照实验识别方向锚定这一习得捷径~\citep{geirhos2020shortcut}。同时，我们结合视觉对应探测与 Logit Lens，而不将词表投影直接等同于语言的因果使用，从而揭示 Qwen 与 Gemma 不同的内部适应路径。

Mechanistic work shows that visual-token states become progressively aligned with vocabulary-interpretable directions and traces how visual information changes across layers \citep{belrose2023tunedlens,neo2025towards,liu2025visual,kaduri2025whats}; causal tracing further localizes multimodal information pathways \citep{palit2023causal}. Semantic anchoring proposes that models may replace direct visual comparison with reasoning over familiar labels \citep{shahgir2026vlms}. We extend this account to verbalized sub-object structure and identify orientation anchoring through a controlled change to the pose distribution of fine-tuning data \citep{geirhos2020shortcut}. By combining a visual-correspondence probe with the logit lens, rather than equating vocabulary projection with causal reliance on linguistic features, we further reveal distinct adaptation pathways in Qwen and Gemma.

\section{Discussion}
\label{sec:discussion}
%我们从VLMs的语义锚定出发，进一步发现了其方向锚定的特性，这种现象本质上还是语义锚定所带来的。因为VLMs通过描述细节的位置关系来区分对象，当物体经过旋转后这种位置关系就被破坏了。这反映了VLMs其实根本没有利用到视觉信息，反而主要依赖对图片的语言描述。而微调后的模型测试又证明VLMs其实有完成这种类型的任务的能力，但是最终的表征分布走了习得性的捷径。我们认为可能是因为用于后训练的数据分布不均衡导致的，因为大部分训练数据都在进行可以被语言描述的任务，而语言又是其基座语言模型的强项，从而让模型习得了这种捷径。若方向锚定确由数据诱导，它应出现在任何以 VLM 为骨干的系统中，LIBERO-Plus 报告的视角脆弱性很可能是同一现象在控制任务上的下游表现。

Building on semantic anchoring, we identify orientation anchoring and argue that it arises from the same underlying mechanism \citep{shahgir2026vlms}. VLMs distinguish objects by linguistically encoding positional relations among local details, but rotation disrupts these relations. This behavior suggests that the models do not genuinely exploit visual information and instead rely primarily on linguistic descriptions of the image. Fine-tuning demonstrates that VLMs have the capacity to solve this class of tasks, but their learned representations follow a shortcut encouraged by the training distribution \citep{geirhos2020shortcut}. We hypothesize that this shortcut results from an imbalanced post-training distribution: most training tasks can be solved through linguistic descriptions, favoring the strongest capability of the language-model backbone. If orientation anchoring is data-induced, it may arise in any system built on a VLM backbone; the viewpoint fragility reported by LIBERO-Plus may be a downstream manifestation of the same phenomenon in control tasks \citep{fei2025liberoplus}.

%\textbf{局限性与未来工作。}本研究仍有两个方面的局限。第一，我们的机制分析仅涵盖 Qwen 和 Gemma 两个开源模型，并主要依赖视觉对应探测与 Logit Lens。这些分析揭示了微调后表征变化的相关性，但尚不能确定模型所采用的因果计算路径。未来工作应扩展到更多开源模型家族，并结合激活修补等因果干预方法，更深入地刻画不同模型的内部表征。第二，我们的实验主要基于合成配对匹配任务以及受控的旋转和缩放变换。尽管微调效果能够泛化到未见的复杂度和形状家族，但其能否迁移到自然图像和具身控制等更真实的场景仍有待验证。未来应进一步评估这种基于变换的微调方法在更广泛的应用中的有效性，尤其是视觉-语言-动作模型。

\noindent\textbf{Limitations and Future Work.} This study has two main limitations. First, our mechanistic analysis covers only two open-source models, Qwen and Gemma, and relies primarily on a visual-correspondence probe and the logit lens. These analyses reveal associations in how representations change after fine-tuning, but do not establish the causal computational pathways used by the models. Future work should examine additional open-source model families and apply causal interventions, such as activation patching, to characterize their internal representations more deeply. Second, our experiments focus on synthetic paired matching with controlled rotations and scaling. Although the benefits of fine-tuning generalize to unseen complexity levels and shape families, transfer to more realistic settings, such as natural images and embodied control, remains untested. Future work should therefore evaluate transformation-based fine-tuning in broader applications, particularly vision-language-action models.

%\section*{References}
% 中：引用格式全文一致；本示例 natbib + BibTeX（pdflatex → bibtex → pdflatex×2）。与 natbib 冲突时可用 \usepackage[nonatbib]{neurips_2026}，并在加载样式前 \PassOptionsToPackage{...}{natbib}（若仍用 natbib）。
% EN: One consistent style; this example uses natbib + BibTeX. If natbib clashes, use \texttt{nonatbib} and \verb|\PassOptionsToPackage| before loading \texttt{neurips\_2026} when needed.
{\small
\bibliographystyle{plainnat}
\bibliography{references}

@inproceedings{alain2017probes,
  author    = {Alain, Guillaume and Bengio, Yoshua},
  title     = {Understanding Intermediate Layers Using Linear Classifier Probes},
  booktitle = {ICLR Workshop},
  year      = {2017}
}

@article{belrose2023tunedlens,
  author  = {Belrose, Nora and Furman, Zach and Smith, Logan and Halawi, Danny and Ostrovsky, Igor and McKinney, Lev and Biderman, Stella and Steinhardt, Jacob},
  title   = {Eliciting Latent Predictions from Transformers with the Tuned Lens},
  journal = {arXiv preprint arXiv:2303.08112},
  year    = {2023}
}

@inproceedings{black2024pi0,
  author    = {Black, Kevin and Brown, Noah and Driess, Danny and Esmail, Adnan and Equi, Michael Robert and Finn, Chelsea and Fusai, Niccolo and Groom, Lachy and Hausman, Karol and Ichter, Brian and Jakubczak, Szymon and Jones, Tim and Ke, Liyiming and Levine, Sergey and Li-Bell, Adrian and Mothukuri, Mohith and Nair, Suraj and Pertsch, Karl and Shi, Lucy Xiaoyang and Smith, Laura and Tanner, James and Vuong, Quan and Walling, Anna and Wang, Haohuan and Zhilinsky, Ury},
  title     = {{$\pi_0$}: A Vision-Language-Action Flow Model for General Robot Control},
  booktitle = {Proceedings of Robotics: Science and Systems},
  year      = {2025},
  month     = {June},
  address   = {Los Angeles, CA, USA},
  doi       = {10.15607/RSS.2025.XXI.010}
}

@inproceedings{elbanani2024probing,
  author    = {El Banani, Mohamed and Raj, Amit and Maninis, Kevis-Kokitsi and Kar, Abhishek and Li, Yuanzhen and Rubinstein, Michael and Sun, Deqing and Guibas, Leonidas and Johnson, Justin and Jampani, Varun},
  title     = {Probing the 3D Awareness of Visual Foundation Models},
  booktitle = {Proceedings of the IEEE/CVF Conference on Computer Vision and Pattern Recognition},
  pages     = {21795--21806},
  year      = {2024},
  doi       = {10.1109/CVPR52733.2024.02059}
}

@inproceedings{fei2025liberoplus,
  author    = {Fei, Senyu and Wang, Siyin and Shi, Junhao and Dai, Zihao and Cai, Jikun and Qian, Pengfang and Ji, Li and He, Xinzhe and Zhang, Shiduo and Fei, Zhaoye and Fu, Jinlan and Gong, Jingjing and Qiu, Xipeng},
  title     = {{LIBERO-Plus}: A Progressive Robustness Benchmark for Visual-Language-Action Models},
  booktitle = {Proceedings of the IEEE/CVF Conference on Computer Vision and Pattern Recognition},
  pages     = {38574--38583},
  year      = {2026}
}

@inproceedings{fu2025hidden,
  author    = {Fu, Stephanie and Bonnen, Tyler and Guillory, Devin and Darrell, Trevor},
  title     = {Hidden in Plain Sight: {VLMs} Overlook Their Visual Representations},
  booktitle = {Conference on Language Modeling},
  year      = {2025}
}

@inproceedings{fu2024blink,
  author    = {Fu, Xingyu and Hu, Yushi and Li, Bangzheng and Feng, Yu and Wang, Haoyu and Lin, Xudong and Roth, Dan and Smith, Noah A. and Ma, Wei-Chiu and Krishna, Ranjay},
  title     = {{BLINK}: Multimodal Large Language Models Can See but Not Perceive},
  booktitle = {Computer Vision -- ECCV 2024},
  series    = {Lecture Notes in Computer Science},
  volume    = {15081},
  pages     = {148--166},
  year      = {2024},
  doi       = {10.1007/978-3-031-73337-6_9}
}

@article{geirhos2020shortcut,
  author  = {Geirhos, Robert and Jacobsen, J{\"o}rn-Henrik and Michaelis, Claudio and Zemel, Richard and Brendel, Wieland and Bethge, Matthias and Wichmann, Felix A.},
  title   = {Shortcut Learning in Deep Neural Networks},
  journal = {Nature Machine Intelligence},
  volume  = {2},
  pages   = {665--673},
  year    = {2020},
  doi     = {10.1038/s42256-020-00257-z}
}

@inproceedings{guan2024hallusionbench,
  author    = {Guan, Tianrui and Liu, Fuxiao and Wu, Xiyang and Xian, Ruiqi and Li, Zongxia and Liu, Xiaoyu and Wang, Xijun and Chen, Lichang and Huang, Furong and Yacoob, Yaser and Manocha, Dinesh and Zhou, Tianyi},
  title     = {{HallusionBench}: An Advanced Diagnostic Suite for Entangled Language Hallucination and Visual Illusion in Large Vision-Language Models},
  booktitle = {Proceedings of the IEEE/CVF Conference on Computer Vision and Pattern Recognition},
  pages     = {14375--14385},
  year      = {2024}
}

@inproceedings{kaduri2025whats,
  author    = {Kaduri, Omri and Bagon, Shai and Dekel, Tali},
  title     = {What's in the Image? A Deep-Dive into the Vision of Vision Language Models},
  booktitle = {Proceedings of the IEEE/CVF Conference on Computer Vision and Pattern Recognition},
  pages     = {14549--14558},
  year      = {2025}
}

@inproceedings{kamath2023up,
  author    = {Kamath, Amita and Hessel, Jack and Chang, Kai-Wei},
  title     = {What's "up" with Vision-Language Models? Investigating Their Struggle with Spatial Reasoning},
  booktitle = {Proceedings of the 2023 Conference on Empirical Methods in Natural Language Processing},
  pages     = {9161--9175},
  publisher = {Association for Computational Linguistics},
  year      = {2023},
  doi       = {10.18653/v1/2023.emnlp-main.568}
}

@inproceedings{kim2025openvla,
  author    = {Kim, Moo Jin and Pertsch, Karl and Karamcheti, Siddharth and Xiao, Ted and Balakrishna, Ashwin and Nair, Suraj and Rafailov, Rafael and Foster, Ethan P. and Sanketi, Pannag R. and Vuong, Quan and Kollar, Thomas and Burchfiel, Benjamin and Tedrake, Russ and Sadigh, Dorsa and Levine, Sergey and Liang, Percy and Finn, Chelsea},
  title     = {{OpenVLA}: An Open-Source Vision-Language-Action Model},
  booktitle = {Proceedings of the 8th Conference on Robot Learning},
  series    = {Proceedings of Machine Learning Research},
  volume    = {270},
  pages     = {2679--2713},
  publisher = {PMLR},
  year      = {2025}
}

@inproceedings{li2023object,
  author    = {Li, Yifan and Du, Yifan and Zhou, Kun and Wang, Jinpeng and Zhao, Xin and Wen, Ji-Rong},
  title     = {Evaluating Object Hallucination in Large Vision-Language Models},
  booktitle = {Proceedings of the 2023 Conference on Empirical Methods in Natural Language Processing},
  pages     = {292--305},
  publisher = {Association for Computational Linguistics},
  year      = {2023},
  doi       = {10.18653/v1/2023.emnlp-main.20}
}

@inproceedings{liu2025visual,
  author    = {Liu, Benlin and Kamath, Amita and Grunde-McLaughlin, Madeleine and Han, Winson and Krishna, Ranjay},
  title     = {Visual Representations inside the Language Model},
  booktitle = {Conference on Language Modeling},
  year      = {2025}
}

@inproceedings{liu2024mitigating,
  author    = {Liu, Fuxiao and Lin, Kevin and Li, Linjie and Wang, Jianfeng and Yacoob, Yaser and Wang, Lijuan},
  title     = {Mitigating Hallucination in Large Multi-Modal Models via Robust Instruction Tuning},
  booktitle = {International Conference on Learning Representations},
  year      = {2024}
}

@inproceedings{neo2025towards,
  author    = {Neo, Clement and Ong, Luke and Torr, Philip and Geva, Mor and Krueger, David and Barez, Fazl},
  title     = {Towards Interpreting Visual Information Processing in Vision-Language Models},
  booktitle = {International Conference on Learning Representations},
  year      = {2025}
}

@misc{nostalgebraist2020logitlens,
  author       = {{nostalgebraist}},
  title        = {Interpreting {GPT}: The Logit Lens},
  howpublished = {LessWrong},
  year         = {2020},
  url          = {https://www.lesswrong.com/posts/AcKRB8wDpdaN6v6ru/interpreting-gpt-the-logit-lens}
}

@inproceedings{palit2023causal,
  author    = {Palit, Vedant and Pandey, Rohan and Arora, Aryaman and Liang, Paul Pu},
  title     = {Towards Vision-Language Mechanistic Interpretability: A Causal Tracing Tool for {BLIP}},
  booktitle = {Proceedings of the IEEE/CVF International Conference on Computer Vision Workshops},
  pages     = {2856--2861},
  year      = {2023}
}

@inproceedings{rahmanzadehgervi2024blind,
  author    = {Rahmanzadehgervi, Pooyan and Bolton, Logan and Taesiri, Mohammad Reza and Nguyen, Anh Totti},
  title     = {Vision Language Models Are Blind},
  booktitle = {Computer Vision -- ACCV 2024},
  series    = {Lecture Notes in Computer Science},
  volume    = {15476},
  pages     = {293--309},
  year      = {2024},
  doi       = {10.1007/978-981-96-0917-8_17}
}

@inproceedings{shahgir2026vlms,
  author    = {Shahgir, Haz Sameen and Chen, Xiaofu and Fu, Yu and Shayegani, Erfan and Abu-Ghazaleh, Nael and Kementchedjhieva, Yova and Dong, Yue},
  title     = {{VLMs} Need Words: Vision Language Models Ignore Visual Detail in Favor of Semantic Anchors},
  booktitle = {Conference on Language Modeling},
  year      = {2026}
}

@inproceedings{tasnim2025orienting,
  author    = {Tasnim, Nazia and Nichols, Keanu and Yan, Yuting and Ikechukwu, Nicholas and Zou, Elva and Ghadiyaram, Deepti and Plummer, Bryan A.},
  title     = {Seeing Isn't Orienting: A Cognitively Informed Hierarchical Benchmark for Object Orientation in {MLLMs}},
  booktitle = {European Conference on Computer Vision},
  year      = {2026}
}

@inproceedings{thrush2022winoground,
  author    = {Thrush, Tristan and Jiang, Ryan and Bartolo, Max and Singh, Amanpreet and Williams, Adina and Kiela, Douwe and Ross, Candace},
  title     = {Winoground: Probing Vision and Language Models for Visio-Linguistic Compositionality},
  booktitle = {Proceedings of the IEEE/CVF Conference on Computer Vision and Pattern Recognition},
  pages     = {5238--5248},
  year      = {2022},
  doi       = {10.1109/CVPR52688.2022.00517}
}

@inproceedings{tong2024eyes,
  author    = {Tong, Shengbang and Liu, Zhuang and Zhai, Yuexiang and Ma, Yi and LeCun, Yann and Xie, Saining},
  title     = {Eyes Wide Shut? Exploring the Visual Shortcomings of Multimodal {LLMs}},
  booktitle = {Proceedings of the IEEE/CVF Conference on Computer Vision and Pattern Recognition},
  pages     = {9568--9578},
  year      = {2024}
}

@inproceedings{yuksekgonul2023bags,
  author    = {Y{\"u}ksekg{\"o}n{\"u}l, Mert and Bianchi, Federico and Kalluri, Pratyusha and Jurafsky, Dan and Zou, James},
  title     = {When and Why Vision-Language Models Behave Like Bags-of-Words, and What to Do About It?},
  booktitle = {International Conference on Learning Representations},
  year      = {2023}
}

@inproceedings{rohrbach2018object,
  author    = {Rohrbach, Anna and Hendricks, Lisa Anne and Burns, Kaylee and Darrell, Trevor and Saenko, Kate},
  title     = {Object Hallucination in Image Captioning},
  booktitle = {Proceedings of the 2018 Conference on Empirical Methods in Natural Language Processing},
  pages     = {4035--4045},
  publisher = {Association for Computational Linguistics},
  year      = {2018},
  doi       = {10.18653/v1/D18-1437}
}
}

\clearpage
\appendix
\section{Explicit Reasoning Process of Opus 5}
\label{app:A}

\begin{figure}[H]
  \centering
  \includegraphics[width=\linewidth]{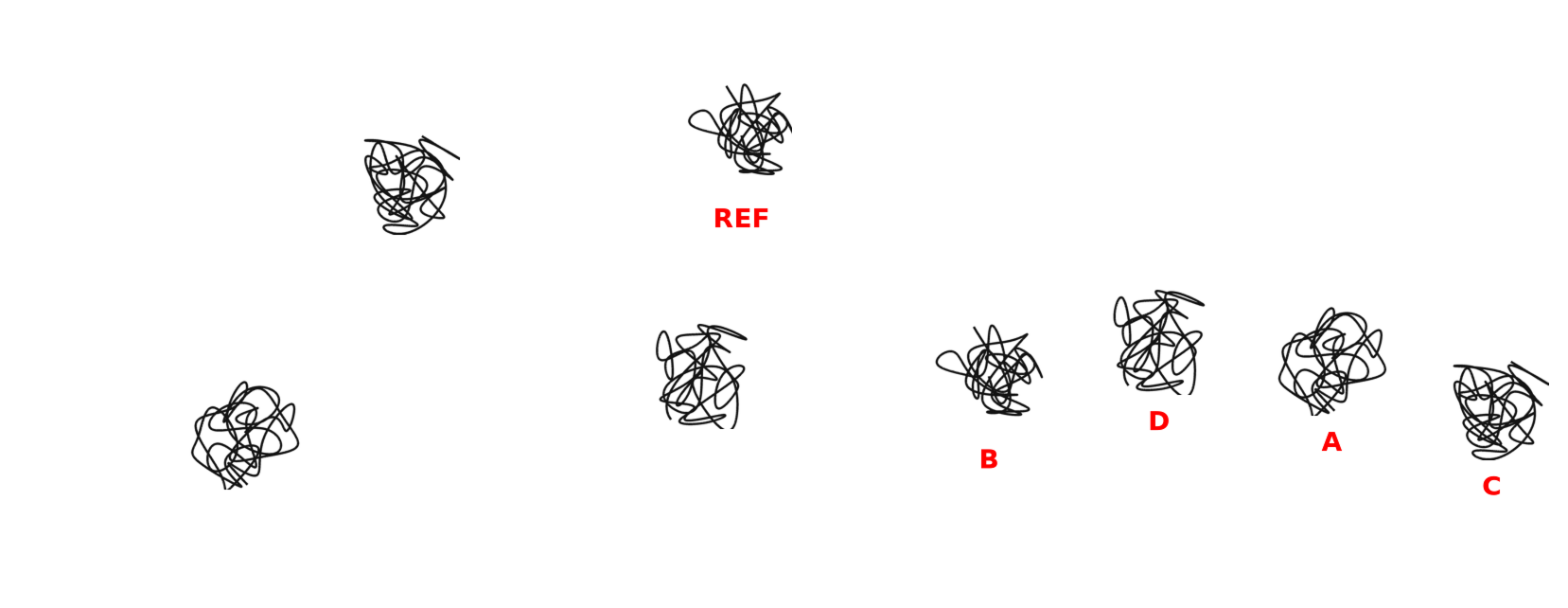}
  \caption{Image pairs used in this evaluation.}
  \label{fig:opus_reasoning_pairs}
\end{figure}

\begin{table}[htbp]
\centering
\caption{Qualitative example on the squiggles matching task. The model is asked
to identify which of the four candidates depicts the same object as the
reference shape, and produces its answer through an explicit feature-by-feature
comparison.}
\label{tab:case-study}
\small
\renewcommand{\arraystretch}{1.2}
\begin{tabular}{@{}p{0.13\linewidth}p{0.83\linewidth}@{}}
\hline
\textbf{Question} &
Choose the object among A, B, C, and D that is the same as REF.
\tabularnewline
\hline
\textbf{Ground truth} & B \tabularnewline
\hline
\textbf{Prediction} & B \tabularnewline
\hline
\textbf{Response} &
\textbf{Identifying features of REF}
\newline
(1)~On the upper left there is a clearly protruding \textbf{closed loop}
(balloon/teardrop-shaped) --- the only isolated loop sticking out of the whole
tangle.
\newline
(2)~The overall mass is roughly \textbf{circular, slightly squarish}, with an
aspect ratio close to~1 --- not an elongated vertical shape.
\newline
(3)~A short \textbf{line tail} extends from the lower right, pointing down and
to the right.
\newline
(4)~A gently sloping arc sweeps across the top, tangent to the main mass.
\par\vspace{2pt}
\textbf{Eliminating the options}
\newline
\textbf{A:} The \textbf{protruding loop is on the upper right}, and the left
side is a dense boundary with none of REF's isolated balloon loop; the top arc
also sits further right. Does not match.
\newline
\textbf{C:} What extends from the upper right is a \textbf{straight segment}
rather than a closed loop, and there is an extra long arc splaying out below the
mass, making the outline flatter overall. Does not match.
\newline
\textbf{D:} The proportions are noticeably \textbf{vertically elongated}, the
top loop stretches out toward the upper right, and the lines through the center
run more vertically. Does not match.
\newline
\textbf{B:} On the upper-left side there is an \textbf{isolated, protruding
teardrop-shaped closed loop}, matching REF in size and direction of protrusion;
the aspect ratio is close to~1; there is a short line tail at the lower right;
and an arc likewise sweeps diagonally across the top. Every feature lines up.
\par\vspace{2pt}
\textbf{Answer: B.} A, C, and D look more like mirror images or
differently-stroked versions of REF than rotations of the same object --- the
key to the judgment is that isolated small loop in the upper left, and only B
preserves both its position relative to the mass and its orientation.
\tabularnewline
\hline
\end{tabular}
\end{table}

\section{Qwen3-VL-2B Logit Lens Top-1 Semantic Token Details}
\label{app:C}

%我们分别对Qwen3-VL-2B的base模型以及两个微调版本做了200次logit lens并记录出每次各层的top-1 token，由于模型只在大约22层以后开始明显出现语音信息，因此数据中我们只列出了20-28层的内容。如图figure5，6和7所示。此外，我们也对Gemma3-4B,做了相同实验，但是几乎没有可用的语义信息，因此我们没有展示。

\begin{figure}[H]
  \centering
  \includegraphics[width=\linewidth]{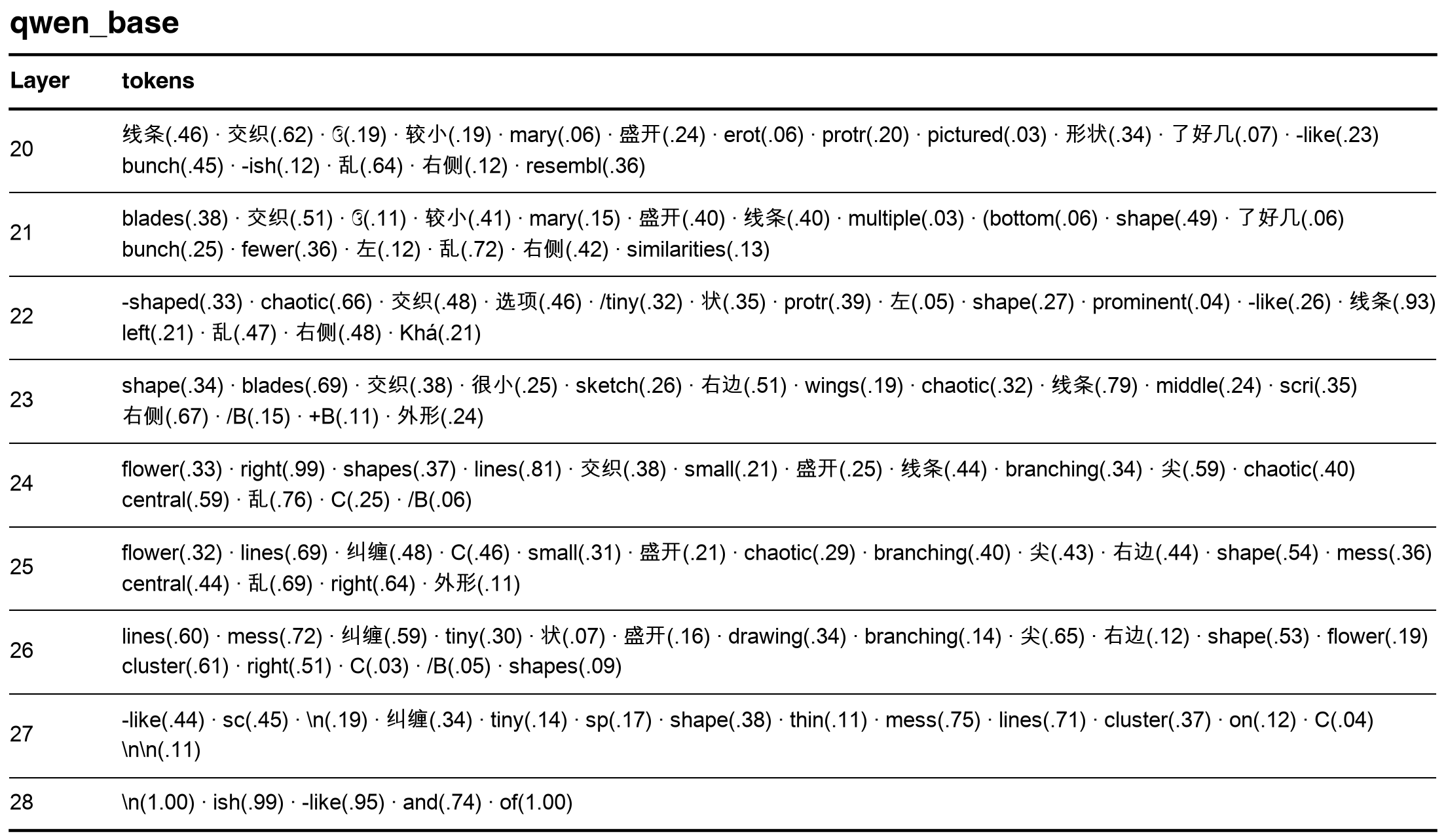}
  \caption{Layer-wise top-1 logit-lens tokens from layers 20--28 for the Qwen3-VL-2B baseline over 200 runs.}
  \label{fig:qwen_base_tokens}
\end{figure}

\begin{figure}[H]
  \centering
  \includegraphics[width=\linewidth]{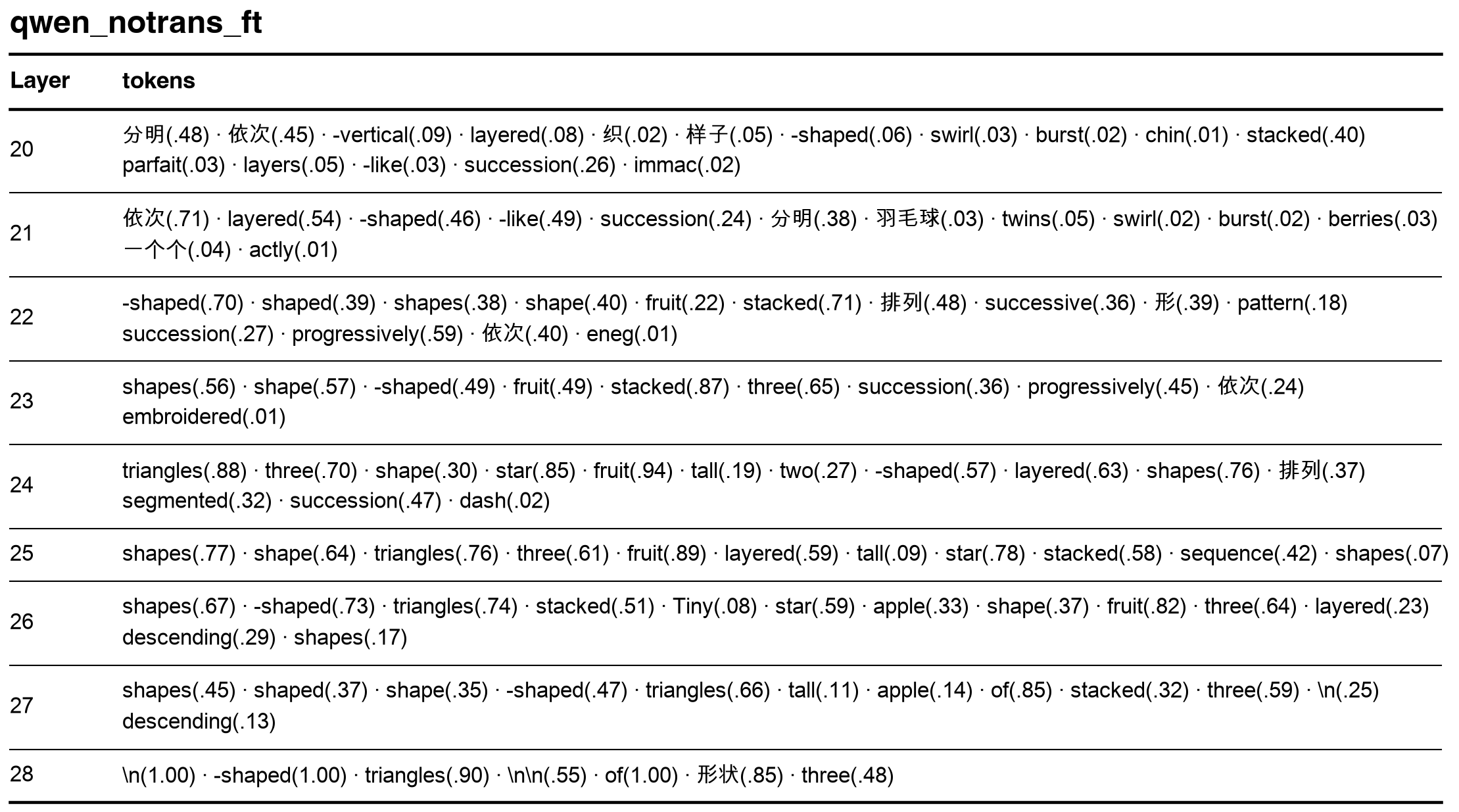}
  \caption{Layer-wise top-1 logit-lens tokens from layers 20--28 for Qwen3-VL-2B fine-tuned without transformations (FT-notrans) over 200 runs.}
  \label{fig:qwen_notrans_tokens}
\end{figure}

\begin{figure}[H]
  \centering
  \includegraphics[width=\linewidth]{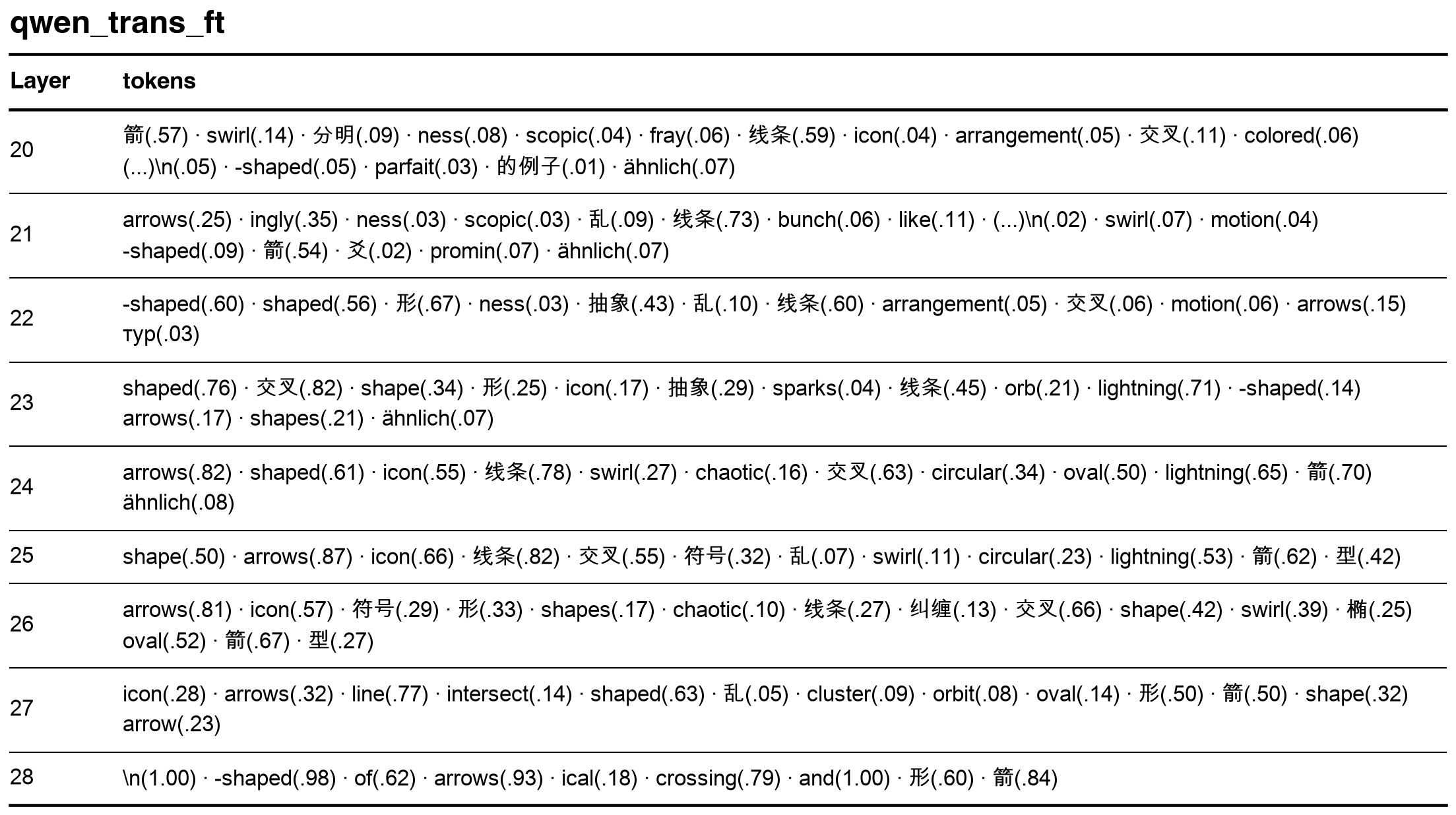}
  \caption{Layer-wise top-1 logit-lens tokens from layers 20--28 for Qwen3-VL-2B fine-tuned with transformations (FT-trans) over 200 runs.}
  \label{fig:qwen_trans_tokens}
\end{figure}

We apply the logit lens to the Qwen3-VL-2B baseline and its two fine-tuned variants over 200 runs, recording the top-1 token at every layer in each run. Because clearly interpretable linguistic information emerges only after approximately layer~22, we report the results for layers 20--28 in Figures~\ref{fig:qwen_base_tokens}--\ref{fig:qwen_trans_tokens}, with confidence scores shown in parentheses. We conduct the same analysis for Gemma~3-4B, but obtain almost no interpretable semantic information and therefore omit those results.

\section{Compute resources}
\label{app:compute}

All experiments on open-weight models were run on a single NVIDIA RTX~PRO~6000 Blackwell Max-Q Workstation Edition GPU (96~GB VRAM) in a local workstation; no cloud provider, multi-GPU setup or distributed training was involved, and no individual experiment exceeded the memory of this single device. We fine-tuned four checkpoints---Qwen3-VL-2B and Gemma~3-4B, each trained once without and once with random transformations---on 1{,}000 training tasks using full-parameter updates in bfloat16 with FlashAttention-2 and AdamW (learning rate $1\times10^{-5}$, gradient-norm clipping at 1.0) for 4 epochs at an effective batch size of 8 (batch size 8 for Qwen3-VL-2B; batch size 2 with 4 gradient-accumulation steps for Gemma~3-4B), taking approximately 0.3~h per run for Qwen3-VL-2B and 1.3~h per run for Gemma~3-4B, or roughly 3~GPU-hours of fine-tuning in total. Evaluation comprises 64{,}000 local forward passes---40{,}000 for the five base models (five models $\times$ eight test sets $\times$ 1{,}000 items) and 24{,}000 for the four fine-tuned checkpoints (four checkpoints $\times$ six test sets $\times$ 1{,}000 items)---at a measured inference throughput of 86.6~s per 1{,}000 items for Qwen3-VL-2B and 393.2~s per 1{,}000 items for Gemma~3-4B, giving approximately 6~GPU-hours for the full evaluation suite, so that all reported open-weight experiments together account for roughly 10~GPU-hours. The proprietary models (Opus~5, GPT-5.6-sol and Qwen3.8-Max) were queried through the OpenRouter API rather than run locally, consuming 1{,}200 requests and 3.96M tokens.

% 中：强烈鼓励匿名补充 ZIP 中附可运行代码供审稿；录用后按政策去匿名链接。审稿人须对材料保密。
% EN: Strongly encouraged to attach reviewable anonymized code; de-anonymize after acceptance as required. Reviewers must keep materials confidential.
\newpage
% 中：Checklist 为投稿强制部分，缺则可能 desk reject；提交前删除 checklist.tex 中 BEGIN/END INSTRUCTIONS 英文说明段，保留标题与题目。
% EN: Checklist is mandatory (desk reject if missing). Before submission, delete the instruction block in \texttt{checklist.tex}, keep the heading and items.
% \input{checklist.tex}

\end{document}